\documentclass[10pt, journal,twoside]{IEEEtran}

\ifCLASSOPTIONcompsoc
\usepackage[nocompress]{cite}
\else
\usepackage{cite}
\fi

\usepackage{epsfig}
\usepackage{amsmath}
\usepackage{amssymb}
\usepackage{amsthm}
\usepackage{cases}
\usepackage{hhline}
\usepackage{caption}
\usepackage{algorithm}
\usepackage{algorithmic}
\usepackage[T1]{fontenc}
\usepackage{color}
\usepackage{tabularx}
\usepackage{booktabs}
\usepackage{makecell}
\usepackage{multirow}
\usepackage{float}
\usepackage{graphicx}
\usepackage{url}
\usepackage{placeins}
\usepackage{xcolor}
\usepackage{colortbl}
\usepackage{comment}
\usepackage{tikz}
\usetikzlibrary{arrows.meta,positioning}
\usepackage{subcaption}

\graphicspath{{Figures/}}
\allowdisplaybreaks

\newtheorem{theorem}{Theorem}
\newtheorem{definition}{Definition}
\newtheorem{corollary}{Corollary}

\begin{document}
\title{A Geometric Theory of Class Subsetting in Neural Collapse with Applications to Machine Unlearning}

\author{Weidong Zheng, Fen Lian, Kongyang Chen, Dongfu Yin
\IEEEcompsocitemizethanks{
\IEEEcompsocthanksitem{Weidong Zheng is with School of Computer Science, Shanghai Jiao Tong University, China. He is also with Guangdong Laboratory of Artificial Intelligence and Digital Economy (SZ), Shenzhen, China.}
\IEEEcompsocthanksitem{Feng Lian is with School of Computer Science and Cyber Engineering, Guangzhou University, China.}
\IEEEcompsocthanksitem{Kongyang Chen is with School of Artificial Intelligence, Guangzhou University, China. He is also with Pazhou Lab, Guangzhou, China. E-mail: kychen@gzhu.edu.cn. (Corresponding author: Kongyang Chen.)}
\IEEEcompsocthanksitem{Dongfu Yin is with Guangdong Laboratory of Artificial Intelligence and Digital Economy (SZ), Shenzhen, China. E-mail: yindongfu@gml.ac.cn. (Corresponding author: Dongfu Yin.)}
}
}

\IEEEtitleabstractindextext{
\begin{abstract}
Deep neural networks exhibit neural collapse (NC) during the terminal phase of training, where last-layer features and classifiers converge to a highly symmetric simplex equiangular tight frame (simplex ETF). Existing NC theory primarily characterizes the geometry of the complete class set, leaving its evolution under class-set changes largely unexplored. This limitation is particularly relevant to class-level machine unlearning, where conventional metrics struggle to detect residual knowledge at the representation level. To address this gap, we introduce Class Center Feature Reversal (CCFR) as a diagnostic method and extend NC theory to varying class sets. First, we establish the subset closure property of simplex ETFs, proving that the recentered class means of any class subset form a simplex ETF. Consequently, the original and retrained models exhibit identical centered cosine similarities among retained classes under ideal NC conditions. Second, we characterize the geometric perturbations induced by global centering, deriving the zero-sum property, a closed-form ratio of pairwise inner products to products of norms, and associated distance relations. Third, we demonstrate that introducing unknown classes induces a structured perturbation, constraining the mean inner product between training-class and unknown-class means to a negative value determined by translation energy. Building on these theoretical results, we propose the retained-class equiangularity error to quantify deviations from the ideal retained-class geometry. This metric provides a representation-level criterion for assessing unlearning effectiveness beyond conventional output-level metrics and helps distinguish genuine knowledge deletion from superficial knowledge suppression.
\end{abstract}

}

\maketitle
\IEEEdisplaynontitleabstractindextext
\IEEEpeerreviewmaketitle

\section{Introduction}

Deep neural networks have continuously advanced the performance frontier in image recognition, speech recognition, and game playing, and in some settings they have reached or surpassed human-level performance. As model scale and training data continue to grow, trained networks differ substantially in their internal parameters across datasets, architectures, and initialization schemes, which makes it difficult to extract unified laws that transcend these differences. Papyan et al. \cite{ref1} introduced a new perspective. When a classification model is trained beyond zero training error, that is, in the terminal phase of training, its last-layer features and classifiers do not remain in an arbitrary state. They spontaneously converge to a highly symmetric geometric structure, which the authors name neural collapse. This geometric simplicity is not an isolated phenomenon. It recurs across network architectures and benchmark datasets, and it is associated with improved generalization, robustness, and interpretability. The terminal phase of training is therefore no longer merely an empirical trick but a theoretical anchor for understanding deep classification models.

Existing NC theory primarily answers one question. When a model is trained to the terminal phase over the complete class set, what configuration do its features and classifiers converge to? How this geometry evolves when the class set itself changes has received much less attention. Many real tasks, however, require changing the class set. Machine unlearning is a representative example. It aims to remove the model's knowledge of selected classes while preserving performance on the remaining classes, which in essence reduces the full class set to a subset. Several questions then arise. Is there a definite algebraic relation between a model trained on all classes and a model retrained only on the retained classes? What properties emerge when unknown classes are introduced and the class means are globally centered? Answering these questions requires a characterization that does not depend on network width, feature dimension, or absolute scale. This paper seeks to fill this theoretical gap.

In machine unlearning, many methods achieve strong performance under existing metrics, yet recent work shows that these metrics cannot reliably determine whether the model has truly forgotten the target classes. Many methods perform only shallow unlearning at the output level, and the model still retains knowledge learned from the forget classes \cite{ref31,ref38}. How to measure genuine forgetting is therefore an urgent question. At its core, this question asks how to determine whether an unlearned model is equivalent to a model retrained on the retain set.

Starting from the algebraic structure of the simplex ETF, this paper systematically advances NC theory and applies it to machine unlearning. We first prove that the simplex ETF property is closed under taking subsets. The centered class means of any class subset again form a simplex ETF. On this basis, we propose that, after centering on the retained classes, the class feature centers of an unlearned model should form a simplex ETF. We then design an evaluation metric that measures whether an unlearned model has the characteristics of a normally trained model. We further study the perturbation of the class-mean configuration induced by global centering. We derive a zero-sum property for arbitrary centered feature vectors, a closed-form expression for the ratio of the sum of pairwise inner products to the sum of products of norms, and distance relations. We also show that the introduction of unknown classes produces a structured perturbation that constrains the mean inner product between the training classes and the unknown classes to a negative value determined by the translation energy. The contributions are summarized as follows.

\begin{enumerate}
\item We prove that the simplex ETF property is closed under taking subsets, extending NC theory from a single terminal configuration to the case in which the class set changes.
\item We study the perturbation of the class-mean configuration induced by global centering, derive a zero-sum property and a closed-form expression for arbitrary centered feature vectors, and reveal the structured perturbation induced by unknown classes.
\item We apply the theory to class-level machine unlearning, design the Class Center Feature Reversal (CCFR) method as a diagnostic case of shallow unlearning, and propose a neural-collapse-based evaluation metric for whether an unlearned model has the characteristics of a normally trained model.
\end{enumerate}

\section{Related Work}

\subsection{Neural Collapse}

Papyan et al. \cite{ref1} found that, after a classification model is trained to the terminal phase, its last-layer features converge to a highly symmetric geometric structure. They summarize this structure through four properties, namely variability collapse (NC1), the simplex ETF structure of the class means (NC2), feature--classifier duality (NC3), and the nearest class center decision rule (NC4). This paper focuses on NC2. After global centering, the class means have equal norm and form a simplex ETF.

Regarding the origin of NC, Zhu et al. \cite{ref2} proved under the unconstrained feature model (UFM) that the cross-entropy loss with weight decay has the NC configuration as its unique global minimizer and that all other critical points are strict saddle points. Zhou et al. \cite{ref3} provided the corresponding global optimization landscape under the mean squared error loss. The layer-peeled model \cite{ref4} characterizes the emergence of NC under more realistic constraints. These results show that NC is jointly determined by the loss function and the class structure.

Many of these results assume class balance. Fang et al. \cite{ref4} found that, when classes are severely imbalanced, minority-class features collapse to the same vector. Thrampoulidis et al. \cite{ref5} used the singular value decomposition of the label matrix to characterize imbalanced geometry and derived the SELI configuration, which is independent of class proportions. Hong and Ling \cite{ref6} proved under the cross-entropy UFM that within-class collapse still holds and derived a sharp threshold for minority collapse. These works indicate that the equiangular and equinorm properties of the ETF depend on class composition. Sezer \cite{ref7} showed that simplex ETFs with different numbers of classes are not nested, so the construction of progressively expanding an ETF after adding classes no longer holds.

Fickus et al. \cite{ref8} characterized equiangular tight frames that contain regular simplex subsets. In that setting, a proper subset of a simplex ETF preserves the pairwise inner product and angle of the original frame, but its coherence still follows that of the original frame. The coherence required for a regular simplex is determined by the subset size. The two quantities are generally unequal, so the subset itself usually no longer forms a simplex ETF matching its number of classes. This conclusion concerns the original subset without recentering. Le et al. \cite{ref12} showed from a projection perspective that a simplex ETF remains an ETF in a lower-dimensional space after orthogonal projection. Their result changes the subspace in which the vectors lie, but it does not address the geometric evolution caused by recentering after the class set is reduced. Li et al. \cite{ref13} proved that, in the open-set setting, the classifier vectors of unknown classes coincide with one another and are orthogonal to those of known classes. Their result concerns classifiers and does not characterize the shift of feature-layer class means when the reference set is contaminated.

In terms of perturbation and dynamics, Tirer et al. \cite{ref9}, Galanti et al. \cite{ref10}, and Wang et al. \cite{ref11} studied near-collapse perturbations, the transferability of collapsed structures, and classifier-level and feature-level forgetting in replay-based continual learning, respectively. These works assume a fixed class set and do not address the geometric perturbation caused by a change in the centering reference set when classes are removed or unknown classes are introduced.

\subsection{Machine Unlearning}

With the growth of large-scale data, models rely on massive datasets to achieve strong performance, yet these datasets may contain private or outdated information. Many studies have shown that adversaries can infer or recover sensitive training data from deployed models through membership inference attacks, model inversion attacks, and related techniques \cite{ref14,ref15,ref16}. Legislation has accordingly granted users the right to request deletion of personal data. Because the data requested for deletion are often much smaller than the retained data, retraining a model from scratch after removing the forget data is computationally expensive and time-consuming \cite{ref18,ref19}.

Machine unlearning \cite{ref17} was proposed to efficiently eliminate the influence of specific data on a model. Exact unlearning methods represented by SISA \cite{ref20,ref21,ref22} reduce the cost through data sharding and submodel retraining, but they incur high storage overhead. Gradient-based methods coordinate gradient ascent and descent to achieve forgetting and retention \cite{ref27,ref38}. Knowledge-distillation-based methods use a teacher--student framework to transfer retained knowledge and suppress forget knowledge \cite{ref23,ref25,ref28}. Noise-based methods \cite{ref24,ref30} and overfitting-based methods \cite{ref26} remove the influence of specific samples through noise perturbation and parameter operations, respectively. In addition, \cite{ref12} reformulated unlearning at the representation level, proved that a simplex ETF remains a lower-dimensional ETF after orthogonal projection, and gave a closed-form unlearning operator.

\subsection{Shallow Unlearning}

Recently, a growing body of work has questioned whether a decrease in forget-class accuracy truly implies that the relevant knowledge has been removed. Many unlearning methods achieve significant output-level forgetting while the internal representations still contain substantial information about the forget targets. This phenomenon is called shallow unlearning \cite{ref31}. Further analysis shows that forgotten information can often be effectively recovered through representation-level probing, which suggests that superficial forgetting may arise from feature--classifier misalignment rather than genuine knowledge deletion \cite{ref32}.

To overcome the limitations of output-behavior evaluation, recent studies have proposed representation-level auditing and certification frameworks, including linear-probe recovery, feature separability analysis, and representation similarity measurement \cite{ref33,ref34}. Other work distinguishes knowledge suppression from knowledge deletion and emphasizes their essential difference at the representation level \cite{ref35}. Similar phenomena have been observed in generative models. A deleted concept may reappear under certain conditions, which indicates that unlearning does not necessarily correspond to complete elimination of knowledge \cite{ref36}.

Motivated by these studies, an increasing number of works explore more thorough representation-level unlearning strategies \cite{ref37,ref39} and analyze the role of the classification head in class-level machine unlearning. They point out that classification-head bias can lead to overestimated unlearning and misleading evaluation results \cite{ref38}.

\section{Theoretical Analysis}

To explain our theory, we first introduce the NC phenomenon proposed by Papyan et al. \cite{ref1}. NC occurs in the terminal phase of training. When the training error approaches zero, the last-layer features and classifiers exhibit a highly symmetric structure, which is mainly characterized by four properties. Variability collapse (NC1) means that all features of samples from the same class collapse to the class mean and within-class variation disappears. The simplex ETF structure (NC2) means that the class means after subtracting the global mean form an equiangular tight frame with maximally separated and symmetric directions. Feature--classifier alignment (NC3) means that each class mean is aligned in direction with the corresponding last-layer classifier weight. The nearest class center decision rule (NC4) means that the classifier is equivalent to a nearest class center (NCC) classifier, which predicts the class whose mean is closest to the feature.

\subsection{Subset Closure of the Simplex ETF}

Let $\mathcal C=\{1,\dots,C\}$, and let the model be trained on $C$ classes to the terminal phase. Let $\mu_i$ be the class mean of the $i$-th class. For a finite index set $S$ and a vector family $(x_i)_{i\in S}$, we define
\begin{equation}
\bar x_S:=\frac{1}{|S|}\sum_{i\in S}x_i.
\end{equation}

For completeness, we recall the standard definition of a simplex ETF \cite{ref1,ref8}.

\begin{definition}
Let $\mathcal I$ be a finite index set, $N=|\mathcal I|\ge 2$, and $\rho>0$. A vector family $(z_i)_{i\in\mathcal I}$ is an $(N,\rho)$-simplex ETF if
\begin{equation}
\|z_i\|=\rho\quad(\forall i\in\mathcal I),\qquad
z_i\cdot z_j=-\frac{\rho^2}{N-1}\quad(\forall i\ne j\in\mathcal I).
\label{eq:etf}
\end{equation}
\end{definition}

\begin{theorem}
Let $(x_i)_{i\in\mathcal C}$ be a $(C,\rho)$-simplex ETF, and let $S\subseteq\mathcal C$ with $n:=|S|\in[2,C]$. Define
\begin{equation}
\bar x_S=\frac1n\sum_{j\in S}x_j,\qquad
v_i=x_i-\bar x_S\quad(i\in S).
\label{eq:subset}
\end{equation}
Then
\begin{align}
\text{(i)}\quad &\|v_i\|^2=\rho_S^2,\quad
\rho_S^2:=\rho^2\frac{C(n-1)}{n(C-1)}\quad(\forall i\in S),\\
\text{(ii)}\quad &v_i\cdot v_j=-\frac{\rho_S^2}{n-1}
=-\frac{\rho^2C}{n(C-1)}\quad(\forall i\ne j\in S),\\
\text{(iii)}\quad &\cos(v_i,v_j)
=\frac{v_i\cdot v_j}{\|v_i\|\|v_j\|}
=-\frac1{n-1}\quad(\forall i\ne j\in S).
\end{align}
In particular, $\{v_i\}_{i\in S}$ itself is an $(n,\rho_S)$-simplex ETF.
\end{theorem}

The subset closure in Theorem~1 is understood as taking a subset and then recentering it by the subset mean. If one takes the subset without recentering, then for any $i\ne j$ the inner product remains $-\rho^2/(C-1)$ and the cosine remains $-1/(C-1)$. This is the original $C$-class value rather than the $-1/(n-1)$ required for an $n$-class configuration. After recentering, the inner product becomes $-\rho^2C/[n(C-1)]$, the radius changes from $\rho$ to $\rho_S=\rho\sqrt{C(n-1)/[n(C-1)]}$, and the subset again satisfies the equal-norm and equal-angle conditions. When $n=C$, $\rho_S=\rho$. When $n<C$, $\rho_S<\rho$. The scaling factor $\rho_S/\rho$ depends only on $C$ and $n$ and is independent of the feature dimension, network width, and absolute scale.

Theorem~1 separates the angular structure from the absolute scale. After recentering, the cosine between any two distinct classes in the subset depends only on $n$, whereas the radius also depends on the original $C$ and $\rho$. The original and retrained models generally have different radii on the retained classes, so a cross-model comparison should rely on the common angular structure. As long as both models are recentered on the same reference set, their cosine similarities provide a common basis even when their full class counts and training scales differ. Absolute norms, in contrast, are not directly comparable. This observation also implies that the reference set must be specified explicitly whenever the class set changes. For machine unlearning, the retained class set of the original model is a subset of its full class set. Theorem~1 therefore gives the ideal equiangular structure of the retained class means after $\mathcal R$-centering. The subsequent comparison and the definition of the retained-class equiangularity error are based on this structure.

\subsection{Centering Analysis of Class Means}

Let the training class set be $\mathcal K$, the unknown class set be $\mathcal U$, and $\mathcal C=\mathcal K\cup\mathcal U$, with $C=K+U$. Let $\mu_i\in\mathbb R^d$ be the feature mean of the $i$-th class, where $d$ is the feature dimension. Define
\begin{equation}
\bar\mu_{\mathcal K}=\frac1K\sum_{i\in\mathcal K}\mu_i,\quad
\bar\mu_{\mathcal U}=\frac1U\sum_{i\in\mathcal U}\mu_i,\quad
\bar\mu_{\mathcal C}=\frac1C\sum_{i\in\mathcal C}\mu_i.
\label{eq:means}
\end{equation}
After centering, we define
\begin{equation}
v_i=\mu_i-\bar\mu_{\mathcal K},\quad
c_i=\mu_i-\bar\mu_{\mathcal C},\quad
\bar v_{\mathcal U}:=\frac1U\sum_{u\in\mathcal U}v_u
=\bar\mu_{\mathcal U}-\bar\mu_{\mathcal K}.
\label{eq:centered}
\end{equation}
The translation vector is
\begin{equation}
\begin{aligned}
\eta&=\bar\mu_{\mathcal C}-\bar\mu_{\mathcal K}
=\frac1C(K\bar\mu_{\mathcal K}+U\bar\mu_{\mathcal U})-\bar\mu_{\mathcal K}\\
&=\frac UC(\bar\mu_{\mathcal U}-\bar\mu_{\mathcal K})
=\frac UC\bar v_{\mathcal U}.
\end{aligned}
\label{eq:eta}
\end{equation}

We define $n_i=\|c_i\|$, $S_1=\sum_{i\in\mathcal C}n_i$, and $S_2=\sum_{i\in\mathcal C}n_i^2$. The Gram matrix is $G=(c_i\cdot c_j)$, and therefore $\operatorname{tr}G=S_2$. We use $\sum_{i\ne j}$ to denote all $C(C-1)$ ordered pairs and $\sum_{i<j}$ to denote all $C(C-1)/2$ unordered pairs. The all-ones vector is denoted by $\mathbf 1$. For two vectors $u,v$, we write $\cos(u,v)=u\cdot v/(\|u\|\|v\|)$ for their cosine similarity.

\subsubsection{Properties for Arbitrary Vectors}

We begin with an arbitrary family of globally centered vectors and record only the properties that do not depend on the simplex ETF structure. These properties provide the algebraic basis for the global ratio and distance relations derived below. After that, we specialize to the training and unknown class sets.
\begin{theorem}
The following three identities hold.
\begin{enumerate}
\item $\sum_{i\in\mathcal C}c_i=0$.
\item $\sum_{i\ne j}c_i\cdot c_j=-S_2$, which is equivalent to $\mathbf 1^\top G\mathbf 1=0$.
\item $G\mathbf 1=0$, $\operatorname{tr}G=S_2$, $G$ is positive semidefinite, and $0$ is an eigenvalue of $G$.
\end{enumerate}
\end{theorem}

The first identity follows because every $c_i$ is obtained by subtracting the global mean, so the sum of all centered vectors cancels exactly. The second identity states that the sum of all pairwise inner products equals the negative of the sum of squared norms. The third identity describes the Gram matrix. The equality $G\mathbf 1=0$ means that every row sums to zero, and $\operatorname{tr}G=S_2$ means that the trace equals the sum of squared norms. In addition, $G$ is positive semidefinite and has zero as an eigenvalue.

\begin{theorem}
The ratio of the sum of pairwise inner products over all ordered pairs to the sum of products of norms is
\begin{equation}
\begin{aligned}
&\sum_{i\ne j}
\left(\frac{\|c_i\|\|c_j\|}{\sum_{i\ne j}\|c_i\|\|c_j\|}\right)\cos(c_i,c_j)\\
&\quad =
\frac{\sum_{i\ne j}c_i\cdot c_j}{\sum_{i\ne j}\|c_i\|\|c_j\|}
=-\frac{S_2}{S_1^2-S_2}.
\end{aligned}
\label{eq:ratio}
\end{equation}
\end{theorem}

The factor $\|c_i\|\|c_j\|/\sum_{i\ne j}\|c_i\|\|c_j\|$ normalizes the product of norms. The left-hand side is a global weighted average cosine with these normalized products as weights, while the right-hand side depends only on the norms. This identity therefore imposes an algebraic constraint between the norms and angles of globally centered feature vectors.

\begin{theorem}
Let $\Delta_{ij}=c_i-c_j$. Then
\begin{enumerate}
\item $\sum_{i<j}\|\Delta_{ij}\|^2=CS_2$.
\item $\cos(c_i,c_j)=\dfrac{\|c_i\|^2+\|c_j\|^2-\|\Delta_{ij}\|^2}{2\|c_i\|\|c_j\|}$.
\end{enumerate}
\end{theorem}

The first identity states that the sum of squared distances over all unordered pairs is locked to $C$ times the sum of squared norms, regardless of how the centered vectors are distributed in space. The second identity is the standard cosine rule.

\subsubsection{Properties for Unknown Classes}

By NC2, the training-class feature means form a $(K,\rho)$-simplex ETF in the training-class frame, so
\begin{equation}
\sum_{i\in\mathcal K}v_i=0,\qquad
\|v_i\|=\rho,\qquad
v_i\cdot v_j=-\frac{\rho^2}{K-1}\quad(i\ne j).
\label{eq:training_etf}
\end{equation}

We define
\begin{equation}
t=\frac{\|\eta\|^2}{\rho^2},
\label{eq:t}
\end{equation}
where $\|\eta\|^2$ is the squared translation energy and $\rho$ is the common norm of the original training-class feature means. The quantity $t$ measures the translation energy relative to the baseline energy. We define
\begin{equation}
a_i=\eta\cdot v_i.
\label{eq:ai}
\end{equation}
Since $\|v_i\|=\rho$, $a_i$ equals the scalar projection of $\eta$ onto the direction of $v_i$ multiplied by $\rho$. Moreover, the zero-sum property gives $\sum_{i\in\mathcal K}a_i=0$.

\begin{theorem}
Under \eqref{eq:training_etf}, for $i\ne j\in\mathcal K$,
\begin{align}
\text{(i)}\quad &c_i\cdot c_j=\rho^2\Bigl(t-\frac1{K-1}\Bigr)-(a_i+a_j).\\
\text{(ii)}\quad &\frac1{K(K-1)}\sum_{i\ne j\in\mathcal K}c_i\cdot c_j
=\rho^2\Bigl(t-\frac1{K-1}\Bigr).\\
\text{(iii)}\quad &\frac1{K(K-1)}
\sum_{i\ne j\in\mathcal K}
\left[c_i\cdot c_j-\frac1{K(K-1)}\sum_{p\ne q\in\mathcal K}c_p\cdot c_q\right]^2 \notag\\
&=\frac1{K(K-1)}\sum_{i\ne j\in\mathcal K}(a_i+a_j)^2 \notag\\
&=\frac{2(K-2)}{K-1}\cdot\frac1K\sum_{i\in\mathcal K}a_i^2.
\end{align}
\end{theorem}

Compared with \eqref{eq:training_etf}, the first term in (i), $\rho^2(t-1/(K-1))$, is the global baseline shift caused by $t$, and the second term, $-(a_i+a_j)$, is the pair-dependent local perturbation caused by the translation direction. The effect of global centering on the original perfect structure is therefore not arbitrary but a highly structured  perturbation. Even if the global baseline is raised by the translation energy, the system remains equiangular when all $a_i$ are equal. However, the variation of $a_i$ across training classes causes the inner products to degrade differently across pairs.

Although the local perturbation changes the specific inner product of each pair, (ii) reveals a conservation law at the macro-statistical level. The zero-sum constraint ensures that the total of the translation projections vanishes, so all local perturbation terms cancel when averaged over all pairs. The average inner product of the training classes is therefore redefined by the global energy $t$, yet its value is exactly the new baseline controlled by $t$. This shows that the local directional perturbation breaks equiangularity without contaminating the global baseline energy. Property (iii) measures the dispersion of the actual inner products around the new baseline. The energy $t$ raises the global baseline, while $a_i$ determines whether the system remains equiangular. The dispersion is zero if and only if $\eta$ is orthogonal to $\operatorname{span}\{v_i\}_{i\in\mathcal K}$. In that case, although the baseline energy has been changed by $t$, the system still maintains perfect equiangularity.

\begin{theorem}
Under \eqref{eq:training_etf}, the total inner product between the training-class and unknown-class feature means is negative. Specifically,
\begin{equation}
\sum_{i\in\mathcal K}\sum_{u\in\mathcal U}(c_i\cdot c_u)=-K^2\|\eta\|^2.
\label{eq:cross_sum}
\end{equation}
The ratio of the mean inner product between the training classes and the unknown classes to the mean inner product within the training classes is
\begin{equation}
\frac{\frac1{KU}\sum_{i\in\mathcal K}\sum_{u\in\mathcal U}(c_i\cdot c_u)}
{\frac1{K(K-1)}\sum_{i\ne j\in\mathcal K}c_i\cdot c_j}
=\frac KU\cdot\frac{t}{\frac1{K-1}-t}.
\label{eq:cross_ratio}
\end{equation}
\end{theorem}

Equation \eqref{eq:cross_sum} shows that, whenever unknown classes $\mathcal U$ exist, global centering locks the total inner product between the training classes and the unknown classes to a definite negative value dominated by the translation energy. The translation effect caused by full $\mathcal C$-centering reconstructs the internal geometry of the training classes and also creates a cross-group correlation between the training and unknown classes. Equation \eqref{eq:cross_ratio} compares the mean cross-group inner product with the mean within-training-class inner product, thereby quantifying the relative strength of mutual interference between the two groups. In \eqref{eq:cross_ratio}, the feature dimension $d$ and the original common norm $\rho$ cancel out. This means that the interference strength between known and unknown classes depends only on the number of known classes $K$, the number of unknown classes $U$, and the relative translation energy $t$, regardless of network width or absolute feature scale.In the extreme case \(t\to1/(K-1)\), the denominator of the ratio approaches
zero and the ratio diverges, while the mean pairwise inner product within the
training classes approaches zero. This does not imply that all training
classes become mutually orthogonal. At the limit,
\(c_i\cdot c_j=-(a_i+a_j)\), so individual pairs can remain non-orthogonal.
The average repulsive component that maintains the classification boundary
therefore vanishes. In open-set recognition, this indicates that the translation effect induced by unknown classes cancels the discriminative cohesion of the known classes, removes the rejection barrier against unknown-class features, and causes severe confusion between known and unknown features.

\subsection{Implications and Applications to Machine Unlearning}

\subsubsection{Implications for Machine Unlearning}

We use the superscripts $\mathrm{orig}$ and $\mathrm{ret}$ to denote the original model and the retrained model, respectively. The original model is trained on all $C$ classes, while the retrained model is trained only on the retained class set $\mathcal R\subseteq\mathcal C$. Let $R:=|\mathcal R|\ge2$. The global means of the two models are
\begin{equation}
\mu_G^{\mathrm{orig}}:=\bar\mu_{\mathcal C}^{\mathrm{orig}},\qquad
\mu_G^{\mathrm{ret}}:=\bar\mu_{\mathcal R}^{\mathrm{ret}}.
\end{equation}
The centered class means are
\begin{equation}
\begin{aligned}
c_i^{\mathrm{orig}}&:=\mu_i^{\mathrm{orig}}-\mu_G^{\mathrm{orig}}\quad(i\in\mathcal C),\\
c_i^{\mathrm{ret}}&:=\mu_i^{\mathrm{ret}}-\mu_G^{\mathrm{ret}}\quad(i\in\mathcal R).
\end{aligned}
\label{eq:centered_models}
\end{equation}
By NC2 in \cite{ref1}, the families $(c_i^{\mathrm{orig}})_{i\in\mathcal C}$ and $(c_i^{\mathrm{ret}})_{i\in\mathcal R}$ are a $(C,\rho_{\mathrm{orig}})$-simplex ETF and an $(R,\rho_{\mathrm{ret}})$-simplex ETF, respectively, where $\rho_{\mathrm{orig}},\rho_{\mathrm{ret}}>0$ are determined by training and are generally unequal. Theorem 1 yields the following three corollaries.

\begin{corollary}
After centering by the mean of class means over $\mathcal R$, the two models have identical cosines on the retained classes. That is,
\begin{equation}
\begin{aligned}
\cos(v_i^{\mathrm{orig}},v_j^{\mathrm{orig}})
&=\cos(v_i^{\mathrm{ret}},v_j^{\mathrm{ret}}) \\
&=-\frac{1}{R-1}\quad(\forall\, i\ne j\in\mathcal R),
\end{aligned}
\label{eq:cor1}
\end{equation}
where
\begin{equation}
v_i^{\mathrm{orig}}:=\mu_i^{\mathrm{orig}}-\bar\mu_{\mathcal R}^{\mathrm{orig}},
\qquad
v_i^{\mathrm{ret}}:=\mu_i^{\mathrm{ret}}-\bar\mu_{\mathcal R}^{\mathrm{ret}}.
\label{eq:v_R}
\end{equation}
\end{corollary}

\begin{corollary}
On the original model, let $k:=C-R$, and define
\begin{equation}
\begin{aligned}
\kappa_{\mathcal C}&:=\cos(c_i^{\mathrm{orig}},c_j^{\mathrm{orig}}),\\
\kappa_{\mathcal R}&:=\cos(v_i^{\mathrm{orig}},v_j^{\mathrm{orig}})\quad(i\ne j).
\end{aligned}
\label{eq:kappa_defs}
\end{equation}
Then $\kappa_{\mathcal C}$ and $\kappa_{\mathcal R}$ are independent of the choice of $i,j$, and
\begin{equation}
\begin{aligned}
\kappa_{\mathcal C}&=-\frac1{C-1}, \\
\kappa_{\mathcal R}&=-\frac1{R-1},\\
\kappa_{\mathcal R}-\kappa_{\mathcal C}
&=-\frac{C-R}{(R-1)(C-1)} \\
&=-\frac{k}{(R-1)(C-1)}.
\end{aligned}
\label{eq:cor2}
\end{equation}
\end{corollary}

\begin{corollary}
Let
\begin{equation}
\kappa_{\mathcal R}^{\mathrm{ret}}
:=\cos(c_i^{\mathrm{ret}},c_j^{\mathrm{ret}}).
\end{equation}
Then
\begin{equation}
\kappa_{\mathcal R}^{\mathrm{ret}}-\kappa_{\mathcal C}
=-\frac{k}{(R-1)(C-1)}.
\label{eq:cor3}
\end{equation}
\end{corollary}

The cross-model comparison and the within-model comparison yield the same difference. The two models have identical pairwise cosines when the centering reference set is the same, and the residual difference is entirely due to the different reference sets $\mathcal C$ and $\mathcal R$. Both models are assumed to satisfy \eqref{eq:etf}. If the retrained model deviates from NC, the deviation of the retrained model must be added to \eqref{eq:cor3}.

\subsubsection{Challenges of Machine Unlearning}

\begin{figure*}[t]
\centering
\begin{subfigure}[b]{0.48\linewidth}
\centering
\includegraphics[width=\linewidth]{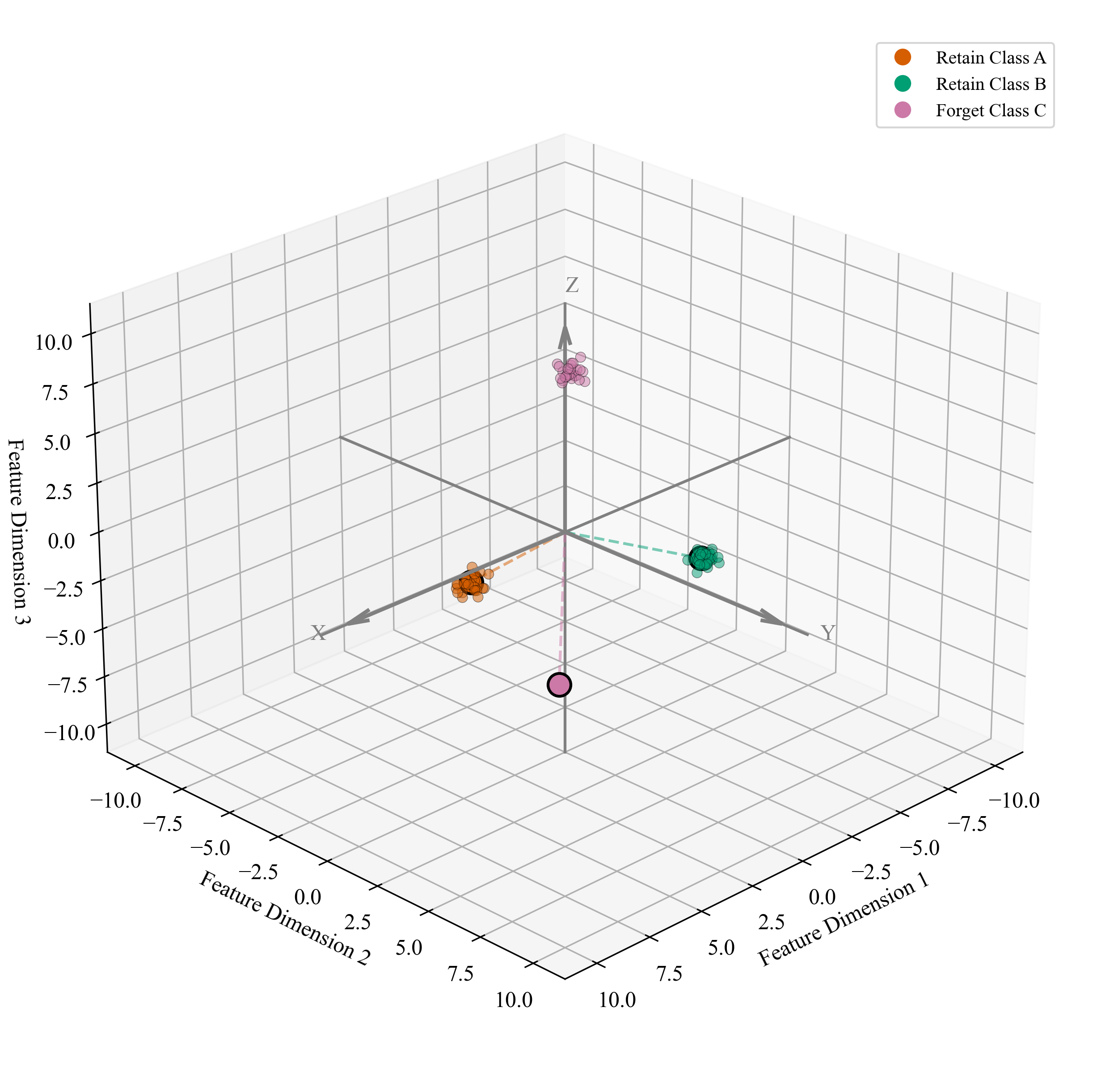}
\caption{Original.}
\end{subfigure}
\hfill
\begin{subfigure}[b]{0.48\linewidth}
\centering
\includegraphics[width=\linewidth]{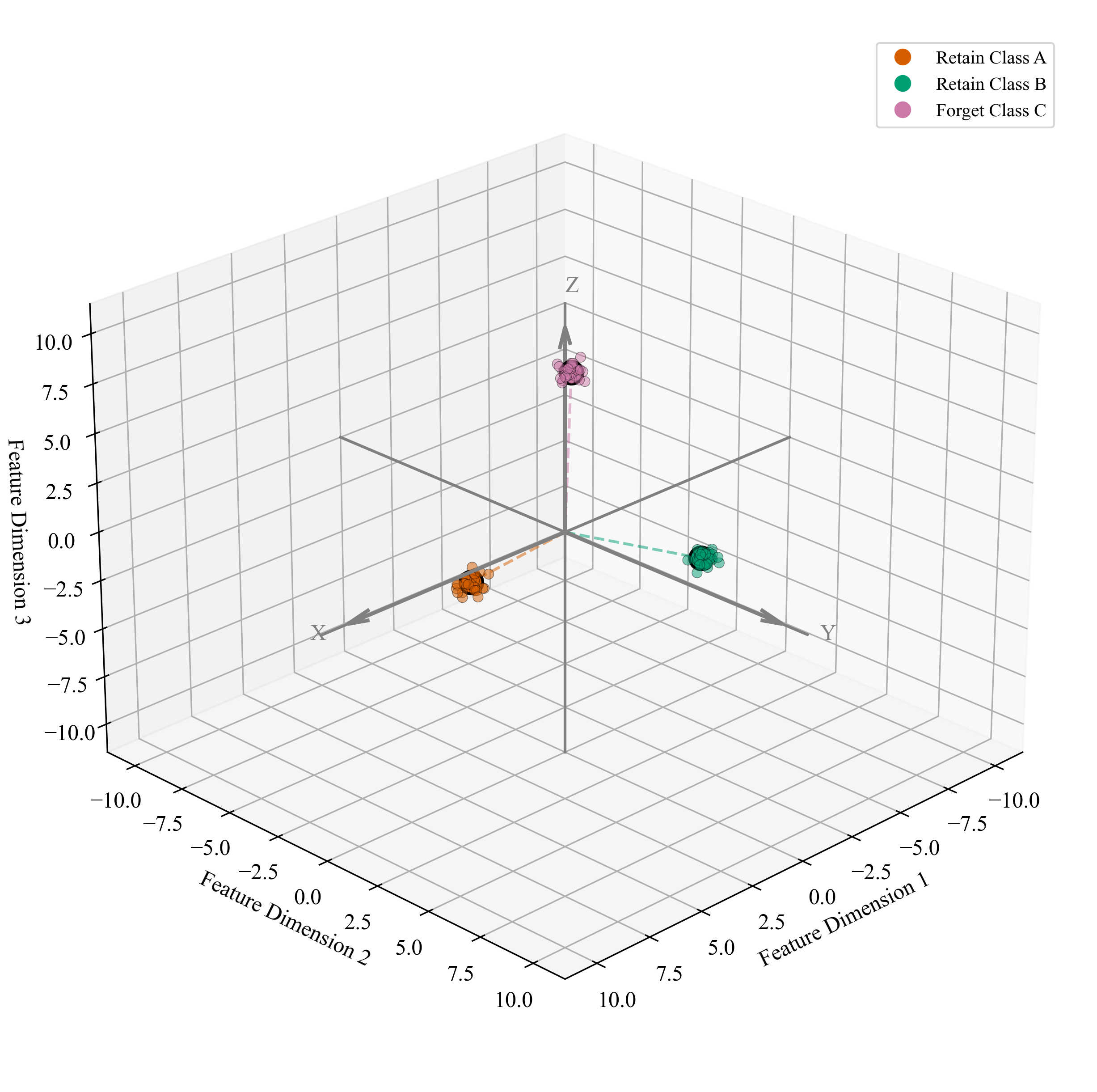}
\caption{After CCFR.}
\end{subfigure}
\caption{CCFR illustration. The small points are synthetic sample feature vectors $h$, and the large markers are class feature centers used as classifier weights $w$. Orange and green denote retained classes, and pink denotes the forget class.}
\label{fig:ccfr}
\end{figure*}

Let $f:\mathbb R^{d_{\mathrm{in}}}\to\mathbb R^C$ be a standard deep neural network classifier. Its last linear classification head is
\begin{equation}
z_k(x)=w_k^\top\phi(x)+b_k,\qquad k=1,\dots,C,
\label{eq:logits}
\end{equation}
where $\phi(x):\mathbb R^{d_{\mathrm{in}}}\to\mathbb R^d$ is a nonlinear feature extractor, $w_k$ is the weight of the $k$-th class, and $b_k$ is its bias. A larger bias indicates a larger prior preference for that class. The linear classifier $(W,b)$ determines the classification boundaries in feature space.

The softmax probability is
\begin{equation}
p_k=\frac{\exp(z_k(x))}{\sum_{j=1}^C\exp(z_j(x))},
\end{equation}
and the cross-entropy loss is
\begin{equation}
\mathcal L(x,y)=-\log p_y(x),
\end{equation}
where $y\in\{1,\dots,C\}$ is the ground-truth label. Backpropagation with respect to $w_k$ yields
\begin{equation}
\frac{\partial\mathcal L}{\partial w_k}
=\bigl(p_k-\delta_{k,y}\bigr)\phi(x),
\qquad
\delta_{k,y}=
\begin{cases}
1,&k=y,\\
0,&k\ne y.
\end{cases}
\label{eq:grad}
\end{equation}
The parameter update is
\begin{equation}
w_k\leftarrow w_k-\alpha\bigl(p_k-\delta_{k,y}\bigr)\phi(x),
\end{equation}
where $\alpha>0$ is the learning rate. When $k=y$ and $p_k<1$, the update increases the component of $w_k$ along $\phi(x)$, and the increase grows as $p_k$ decreases. When $k\ne y$, the update pushes $w_k$ away from $\phi(x)$. For a sample $(x,y)$, let $w_y$ be the classifier weight of class $y$ and let $w_{\mathrm{other}}$ denote the weights of the other classes. The feature vector produced by the feature extractor is $h_y=\phi(x)\in\mathbb R^d$. The vector $w_k$ is essentially the class feature center learned during training. A larger inner product between $h_y$ and $w_k$ indicates a larger probability that the sample belongs to class $k$. In general, $h_y\cdot w_y>h_y\cdot w_{\mathrm{other}}$ is necessary for the sample to be classified correctly.

From a global perspective, the feature extracted for any sample is $h_k=\phi(x)\in\mathbb R^d$, where $k$ is the class of the sample. Since samples from different classes are distinguishable, the corresponding $h_k$ are distinguishable, and the $h_k$ within each class cluster around the class feature center.

In a neural network, the feature dimension $d$ is usually large, so the feature space is difficult to visualize. For illustration, we assume $d=3$ and construct a synthetic feature space, as shown in Fig.~\ref{fig:ccfr}. The data in this space are entirely synthetic and do not represent real model features, but the computation follows the same procedure as in the real setting. The small points in Fig.~\ref{fig:ccfr} represent synthetic feature vectors $h$ from three classes. The large markers at the center of each cluster represent the class feature centers, which we use as the classifier weights $w$. Orange and green denote retained classes, and pink denotes the forget class.

From the previous analysis, the mapping from feature vectors $h$ to class labels is implemented through the classifier weights $w$, and $h$ is compared with all class weights through inner products. Since a larger inner product indicates greater similarity, we want to minimize the inner product between the forget-class feature $h_f$ and its classifier weight $w_f$. To this end, we propose the Class Center Feature Reversal (CCFR) method, which reverses the forget-class classifier weight vector $w_f$ to reduce the similarity between $w_f$ and $h_f$ as much as possible. The modification is
\begin{equation}
w_f'\leftarrow -w_f.
\label{eq:ccfr}
\end{equation}
The resulting logit of the forget class is
\begin{equation}
z_f'(x)=(w_f')^\top\phi(x)+b_f
=-w_f^\top\phi(x)+b_f.
\label{eq:ccfr_logit}
\end{equation}
If the original forget-class logit is positive, reversing the weight reduces it by $2w_f^\top\phi(x)$. As shown in Fig.~\ref{fig:ccfr}, the angle between the feature vector of the forget class and its reversed classifier weight becomes much larger, even much larger than the angles with the other class weights. The feature vector becomes more similar to the other class weights, so its inner product with them becomes larger and the forget-class sample is classified as a retained class. The method performs strongly on all three metrics, namely unlearning time, retained accuracy, and forget accuracy. However, it only modifies the classifier weights and leaves the feature extractor unchanged. The knowledge learned from the forget class remains in the feature extractor, so CCFR is shallow unlearning at the representation level.

\subsubsection{Application to Machine Unlearning}

\begin{figure}[t]
\centering
\includegraphics[width=0.9\columnwidth]{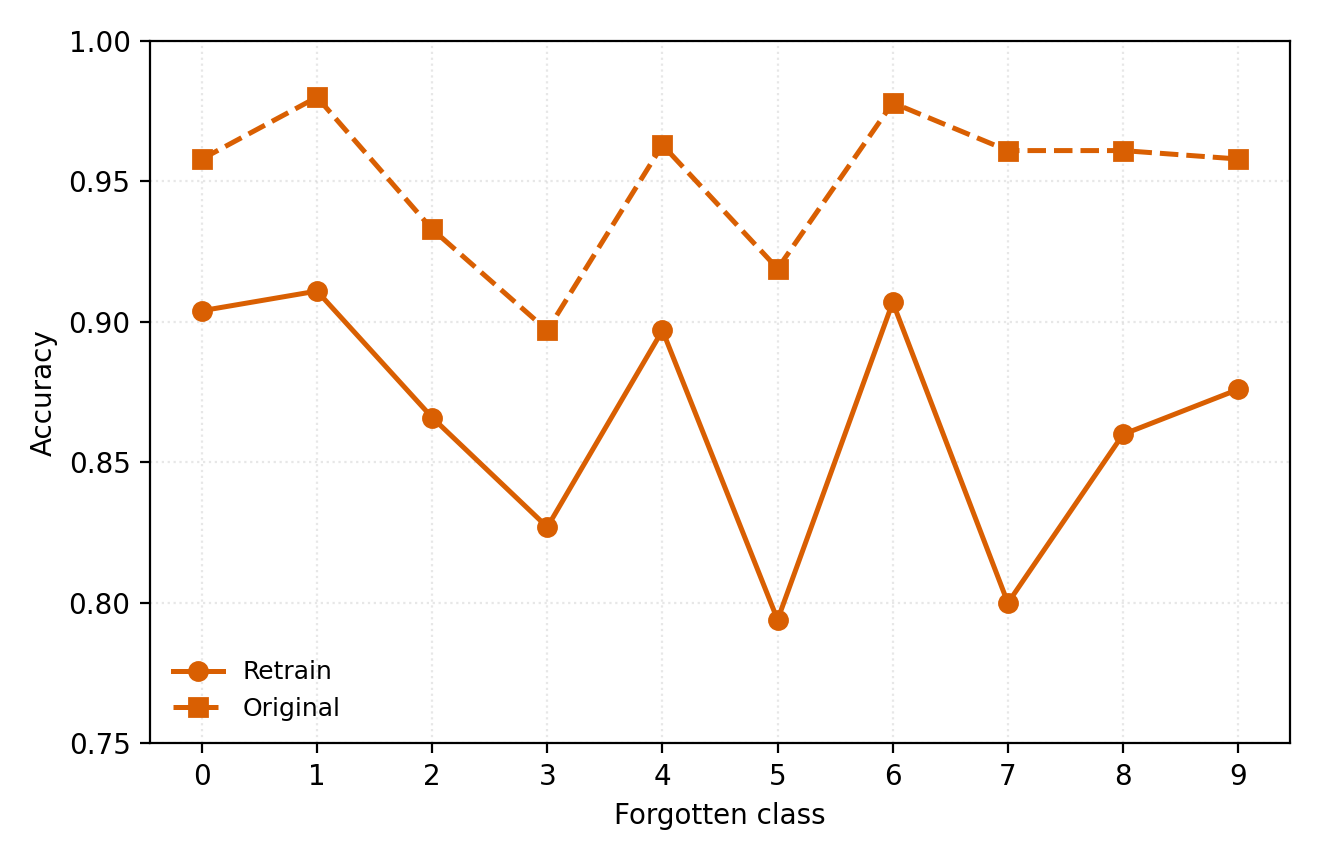}
\caption{Linear-probe accuracy on each forget class when each of the ten CIFAR-10 classes is forgotten individually. The results are shown for the original model and the retrained model.}
\label{fig:probing}
\end{figure}

Although linear probing of the feature extractor has been used to detect whether a model has truly forgotten, it cannot fully measure whether the feature extractor of an unlearned model is equivalent to that of a retrained model. A lower linear-probe accuracy on the forget class is not necessarily better. Because the model has generalization ability, even a feature extractor that has never seen any forget-class sample may still distinguish the forget class when the training and forget classes differ substantially. As shown in Fig.~\ref{fig:probing}, for classes 0, 1, 4, and 6 on CIFAR-10, the linear-probe accuracy on the forget class can reach about 90\%. This indicates that a retrained model can still distinguish the forget class through generalization even if it never saw that class during training.

A low accuracy alone is therefore not a necessary and sufficient condition for genuine forgetting. In contrast, the class feature centers in the feature extractor are a concentrated manifestation of the knowledge learned from the training set, and the geometric configuration formed by all classes, including the forget classes, is a high-level extraction of the training-set features. We therefore argue that the geometric configuration of the class feature centers in the feature extractor is an effective indicator for measuring whether an unlearned model is equivalent to a retrained model.

The class feature centers are the output representation of the feature extractor after unlearning and serve as an important reference for genuine forgetting. A genuinely unlearned model should possess the representation of a model retrained on the retain set, that is, the representation of a normally trained model. It should not exhibit differences from a normally trained model caused by artificial intervention. Therefore, after unlearning, the configuration should satisfy Corollary 1. After $\mathcal R$-centering, we require
\begin{equation}
\begin{aligned}
\cos(v_i^{\mathrm{unlearn}},v_j^{\mathrm{unlearn}})
&=\cos(v_i^{\mathrm{ret}},v_j^{\mathrm{ret}})\\
&=\cos(v_i^{\mathrm{orig}},v_j^{\mathrm{orig}})\\
&=-\frac1{R-1}\quad(\forall i\ne j\in\mathcal R).
\end{aligned}
\label{eq:unlearn_condition}
\end{equation}
where $v_i^{\mathrm{unlearn}}$ and $v_j^{\mathrm{unlearn}}$ are obtained from the unlearned model. This equality shows that the relative geometry of the retained-class centers is independent of whether the model has seen the forget classes. Whether the forget classes were never learned or were learned and then removed, the retained classes follow the same simplex ETF. Based on this observation, we define the retained-class equiangularity error
\begin{equation}
\varepsilon_{\mathrm{ang}}
=\sqrt{
\frac1{R(R-1)}
\sum_{i\ne j\in\mathcal R}
\left(\cos(v_i,v_j)+\frac1{R-1}\right)^2
},
\label{eq:epsilon}
\end{equation}
where $v_i$ and $v_j$ are the $\mathcal R$-centered retained-class feature means. The error $\varepsilon_{\mathrm{ang}}$ is zero if and only if the retained-class feature means form a simplex ETF. We therefore want $\varepsilon_{\mathrm{ang}}$ to be as small as possible after unlearning.

\section{Experiments}

\subsection{Experimental Setting}

\begin{table*}[t]
\centering
\setlength{\tabcolsep}{10pt}
\caption{Retain and forget test accuracy and unlearning time of CCFR on ResNet18 under single-class and multi-class forgetting.}
\label{tab:ccfr_results}
\small
\begin{tabular}{llcccccc}
\toprule
\multirow{2}{*}{Dataset} & \multirow{2}{*}{Method} & \multicolumn{3}{c}{Single-class} & \multicolumn{3}{c}{Multi-class} \\
\cmidrule(lr){3-5}\cmidrule(lr){6-8}
 & & Retain & Forget & Time/s & Retain & Forget & Time/s \\
\midrule
\multirow{2}{*}{CIFAR-10} & Original & 95.53 & 93.20 & -- & 96.20 & 92.70 & -- \\
 & Unlearn & 96.14 & 0.00 & 0.0068 & 97.01 & 0.00 & 0.0307 \\
\midrule
\multirow{2}{*}{CIFAR-100} & Original & 76.49 & 76.00 & -- & 76.00 & 77.41 & -- \\
 & Unlearn & 76.56 & 0.00 & 0.0071 & 77.73 & 0.00 & 0.0069 \\
\midrule
\multirow{2}{*}{Tiny-ImageNet} & Original & 65.18 & 52.00 & -- & 65.06 & 52.66 & -- \\
 & Unlearn & 65.26 & 0.00 & 0.0108 & 65.42 & 0.00 & 0.0108 \\
\bottomrule
\end{tabular}
\end{table*}

\begin{table*}[t]
\centering
\setlength{\tabcolsep}{10pt}
\caption{Linear-probe accuracy on the retain and forget sets after CCFR unlearning on three datasets.}
\label{tab:linear_probe}
\small
\begin{tabular}{llcccc}
\toprule
\multirow{2}{*}{Dataset} & \multirow{2}{*}{Method} & \multicolumn{2}{c}{Single-class} & \multicolumn{2}{c}{Multi-class} \\
\cmidrule(lr){3-4}\cmidrule(lr){5-6}
 & & Retain & Forget & Retain & Forget \\
\midrule
\multirow{2}{*}{CIFAR-10} & Original & 95.44 & 91.50 & 96.12 & 92.53 \\
 & Unlearn & 95.42 & 91.90 & 96.14 & 92.56 \\
\midrule
\multirow{2}{*}{CIFAR-100} & Original & 76.32 & 78.00 & 77.44 & 69.66 \\
 & Unlearn & 76.27 & 77.00 & 77.49 & 71.33 \\
\midrule
\multirow{2}{*}{Tiny-ImageNet} & Original & 64.68 & 52.00 & 64.81 & 50.00 \\
 & Unlearn & 64.74 & 54.00 & 64.86 & 48.66 \\
\bottomrule
\end{tabular}
\end{table*}

\begin{table*}[t]
\centering
\setlength{\tabcolsep}{10pt}
\caption{Retained-class equiangularity error $\varepsilon_{\mathrm{ang}}$ of different models under different forgetting scenarios.}
\label{tab:epsilon}
\small
\begin{tabular}{lcccccc}
\toprule
\multirow{2}{*}{Method} & \multicolumn{2}{c}{CIFAR-10} & \multicolumn{2}{c}{CIFAR-100} & \multicolumn{2}{c}{Tiny-ImageNet} \\
\cmidrule(lr){2-3}\cmidrule(lr){4-5}\cmidrule(lr){6-7}
 & 1 & 3 & 1 & 3 & 1 & 3 \\
\midrule
\rowcolor{gray!12}
Original & 0.0670 & 0.0643 & 0.1091 & 0.0886 & 0.1051 & 0.1060 \\
\rowcolor{gray!12}
Retrain & 0.0641 & 0.0555 & 0.0950 & 0.0871 & 0.1018 & 0.1013 \\
\rowcolor{gray!12}
BiasShift & 0.0670 & 0.0643 & 0.1091 & 0.0886 & 0.1051 & 0.1060 \\
\rowcolor{gray!12}
CCFR & 0.0670 & 0.0643 & 0.1091 & 0.0886 & 0.1051 & 0.1060 \\
FT & 0.0758 & 0.1433 & 0.1265 & 0.1121 & 0.1208 & 0.1317 \\
NegGrad+ & 0.0980 & 0.0756 & 0.1214 & 0.1020 & 0.1164 & 0.1200 \\
Random-label & 0.0709 & 0.0649 & 0.1151 & 0.0948 & 0.1076 & 0.1095 \\
SCRUB & 0.1315 & \textbf{0.3921} & 0.1199 & \textbf{0.2524} & \textbf{0.1540} & \textbf{0.1521} \\
UNSIR & 0.0710 & 0.1126 & \textbf{0.1415} & 0.1291 & 0.1450 & 0.1466 \\
SSD & \textbf{0.2476} & 0.1208 & 0.1127 & 0.0947 & 0.1095 & 0.1109 \\
POUR-D & 0.0695 & 0.1115 & 0.1128 & 0.1128 & 0.1118 & 0.1084 \\
\bottomrule
\end{tabular}
\end{table*}

\subsubsection{Datasets and Models}

We conduct experiments with ResNet18 \cite{ref42} on CIFAR-10, CIFAR-100, and Tiny-ImageNet. The datasets and parameter settings are described in Appendix C.

\subsubsection{Evaluation Metrics}

We evaluate unlearning along four dimensions, namely forgetting extent, post-unlearning model performance, unlearning time, and linear probing. Forgetting extent is measured by the test accuracy of the unlearned model on the forget set, which should ideally be zero. Model performance is measured by the test accuracy on the retain set, which should not decrease substantially. Unlearning time is the time cost of the unlearning process, which should be as small as possible. Linear probing freezes the feature extractor and trains a new linear classifier on top of it using the retain and forget sets. The test accuracy of this classifier on the retain and forget sets is then used to measure how much information about the forget classes remains in the feature extractor.

\subsection{Experimental Results}

\subsubsection{Shallow Unlearning}

Table~\ref{tab:ccfr_results} reports the results of CCFR on ResNet18. CCFR performs strongly on all three metrics. Its unlearning time is almost negligible, its forget-class test accuracy is zero, and its retained-class accuracy even improves in some settings. However, CCFR achieves only output-level forgetting, namely shallow unlearning. The parameters of the feature extractor still retain knowledge learned from the forget classes. As shown in Table~\ref{tab:linear_probe}, training a new linear classifier on the frozen feature extractor restores the model to its pre-unlearning state. This is expected because no parameter of the feature extractor is modified. It is therefore important to quantify whether the feature extractor of the unlearned model is equivalent to that of the retrained model.

Although many methods achieve output-level forgetting, artificial intervention may lead to representations that differ from those of a normally trained model. In our setting, we want to measure whether the feature extractor of an unlearned model is equivalent to that of a retrained model. Since the retrained model is obtained by normal training on the retain set, its retained classes are expected to form a simplex ETF after \(\mathcal R\)-centering.
Other unlearning methods transform the original model into the unlearned model through specific interventions and do not necessarily satisfy this condition. We use $\varepsilon_{\mathrm{ang}}$ to detect this deviation. The results are reported in Table~\ref{tab:epsilon}. SCRUB generally has a large $\varepsilon_{\mathrm{ang}}$, while UNSIR and SSD show large increases in certain datasets and forgetting scenarios. This indicates that unlearning methods are affected differently by the distribution of the forget set. In contrast, Random-label performs best and is the most stable. Since BiasShift and CCFR do not modify the feature extractor, their results are identical to those of the original model. Although $\varepsilon_{\mathrm{ang}}$ cannot fully determine whether an unlearned model is equivalent to a retrained model, it is a necessary condition for equivalence.

\section{Conclusion}

This paper studies the evolution of NC geometry when the class set changes. Starting from the algebraic structure of the simplex ETF, we advance NC theory and apply the results to representation-level evaluation in class-level machine unlearning. Theoretically, we prove that the simplex ETF property is closed under taking subsets. The centered class means of any class subset again form a simplex ETF, which extends NC from a terminal configuration over the full class set to the case in which the class set changes. On this basis, we establish geometric consistency between the original and retrained models on the retained classes. We show that their pairwise cosines after respective centering are identical, that the model difference vanishes under the same centering reference set, and that the residual difference comes only from the different centering sets.

We further provide an algebraic characterization of the perturbation induced by global centering. This characterization includes a zero-sum property for arbitrary centered feature vectors, a closed-form expression for the ratio of the sum of pairwise inner products to the sum of products of norms, and distance relations. We also show that the introduction of unknown classes produces a structured perturbation that constrains the mean inner product between the training classes and the unknown classes by the translation energy. These conclusions depend only on the number of classes and the relative translation energy. They are independent of network width, feature dimension, and absolute scale, and therefore have cross-architecture generality. In terms of application, we formulate class-level machine unlearning as an alignment problem between the retained-class feature geometry and the ideal configuration, define the retained-class equiangularity error as a representation-level criterion, and propose CCFR as a diagnostic case of shallow unlearning. CCFR achieves efficient output-level forgetting by reversing only the forget-class classifier weights. It does not modify the feature extractor, and linear probing shows that forget-class knowledge remains recoverable. This case shows that improved output-level metrics do not necessarily imply removal of feature-level knowledge. The retained-class equiangularity error reveals systematic deviations between unlearning methods and the retrained model. In particular, it identifies methods such as CCFR whose feature layers remain identical to those of the original model, thereby providing an operational basis for distinguishing genuine forgetting from shallow unlearning.

\section*{Acknowledgments}

This work was supported by Guangdong Basic and Applied Basic Research Foundation (No. 2025A1515012874), Research Project of Pazhou Lab for Excellent Young Scholars (No. PZL2021KF0024), Guangdong Undergraduate Teaching Quality and Teaching Reform Project, University Research Project of Guangzhou Education Bureau (No. 2024312189), Shenzhen Science and Technology Program (No. KJZD20240903104400001 and No. ZDYJ20251211141259011), and Research Task Assignment Project from Guangdong Laboratory of Artificial Intelligence, Digital Economy (SZ) (No. GML-26420004) and College Students' Innovative Entrepreneurial Training Plan Program (No. 202511078076).

\bibliographystyle{IEEEtran}
\bibliography{references}

\appendices

\section{Notation}

We summarize the notation used in this paper in Table~\ref{tab:notation}. We use calligraphic letters for sets and italic letters for their cardinalities. The notation $|\cdot|$ denotes set cardinality, and $\|\cdot\|$ denotes the Euclidean norm. The cosine similarity of two vectors $u,v$ is $\cos(u,v)=u\cdot v/(\|u\|\|v\|)$.

\begin{table*}[t]
\centering
\caption{Notation.}
\label{tab:notation}
\small
\begin{tabularx}{\textwidth}{@{}l X@{}}
\toprule
Symbol & Meaning \\
\midrule
$\mathcal C$, $C$ & Set of all classes; $C=|\mathcal C|$ \\
$\mathcal K$, $K$ & Set of training classes; $K=|\mathcal K|$ \\
$\mathcal U$, $U$ & Set of unknown classes; $U=|\mathcal U|$ \\
$\mathcal R$, $R$ & Set of retained classes; $R=|\mathcal R|$ \\
$k$ & Number of removed classes, $k=C-R$ \\
$\mu_i$ & Class mean of class $i$ \\
$\bar\mu_{\mathcal C},\bar\mu_{\mathcal K},\bar\mu_{\mathcal U}$ & Mean of class means over all, training, and unknown classes \\
$c_i$ & $\mathcal C$-centered class mean \\
$v_i$ & $\mathcal K$-centered class mean \\
$v_i^{\mathrm{orig}},v_i^{\mathrm{ret}}$ & $\mathcal R$-centered class means of the original and retrained models \\
$\eta$ & Translation vector \\
$\bar v_{\mathcal U}$ & Mean of the centered class means of unknown classes \\
$\rho,\rho_{\mathrm{orig}},\rho_{\mathrm{ret}}$ & Common norms of the original training classes, the original model, and the retrained model \\
$t$ & Relative translation energy \\
$a_i$ & Inner product of $\eta$ and the training-class centered class mean $v_i$ \\
$\|\cdot\|$, $\cdot$ & Euclidean norm and inner product \\
$\cos(u,v)$ & Cosine similarity \\
$n_i$ & Norm of the $\mathcal C$-centered class mean \\
$S_1,S_2$ & Sum of norms and sum of squared norms \\
$G$ & Gram matrix of the $\mathcal C$-centered class means \\
$\mathbf 1$ & All-ones vector \\
$\kappa_{\mathcal C},\kappa_{\mathcal R}$ & Cosines of $\mathcal C$-centered and $\mathcal R$-centered class means of the original model \\
$\kappa_{\mathcal R}^{\mathrm{ret}}$ & Cosine of the $\mathcal R$-centered class means of the retrained model \\
$\varepsilon_{\mathrm{ang}}$ & Retained-class equiangularity error \\
\bottomrule
\end{tabularx}
\end{table*}

\section{Proofs}

\subsection{Proof of Theorem 1}

Let $\sigma=\sum_{j\in S}x_j$. By \eqref{eq:etf}, the expansion of $\sigma$ contains $n$ diagonal terms and $n(n-1)$ off-diagonal terms. Hence
\begin{align}
\|\sigma\|^2
&=n\rho^2+n(n-1)\Bigl(-\frac{\rho^2}{C-1}\Bigr) \notag\\
&=\rho^2n\Bigl(1-\frac{n-1}{C-1}\Bigr)\notag\\
&=\rho^2\frac{n(C-n)}{C-1}.
\label{eq:sigma}
\end{align}
Thus
\begin{equation}
\|\bar x_S\|^2=\frac{\|\sigma\|^2}{n^2}
=\rho^2\frac{C-n}{n(C-1)}.
\label{eq:xbar}
\end{equation}
For $i\in S$, expanding $x_i\cdot\sigma=\|x_i\|^2+\sum_{j\in S\setminus\{i\}}x_i\cdot x_j$ gives
\begin{equation}
x_i\cdot\sigma
=\rho^2+(n-1)\Bigl(-\frac{\rho^2}{C-1}\Bigr)
=\rho^2\frac{C-n}{C-1}.
\label{eq:xsigma}
\end{equation}
Therefore
\begin{equation}
x_i\cdot\bar x_S=\frac{\rho^2}{n}\frac{C-n}{C-1}.
\label{eq:xi_xbar}
\end{equation}
Using \eqref{eq:sigma}, \eqref{eq:xbar}, and \eqref{eq:xi_xbar}, we obtain
\begin{align}
\|v_i\|^2
&=\|x_i\|^2-2x_i\cdot\bar x_S+\|\bar x_S\|^2 \notag\\
&=\rho^2-\frac{\rho^2}{n}\frac{C-n}{C-1} \notag\\
&=\rho^2\frac{n(C-1)-(C-n)}{n(C-1)}\notag\\
&=\rho^2\frac{C(n-1)}{n(C-1)}.
\label{eq:vi_norm}
\end{align}
This proves (i). For $i\ne j$,
\begin{align}
v_i\cdot v_j
&=x_i\cdot x_j-x_i\cdot\bar x_S-x_j\cdot\bar x_S+\|\bar x_S\|^2 \notag\\
&=-\frac{\rho^2}{C-1}-\frac{\rho^2}{n}\frac{C-n}{C-1} \notag\\
&=-\frac{\rho^2}{C-1}\Bigl(1+\frac{C-n}{n}\Bigr)\notag\\
&=-\frac{\rho^2C}{n(C-1)}.
\label{eq:vi_vj}
\end{align}
By (i), $\|v_i\|=\|v_j\|=\rho_S$. Substituting this into \eqref{eq:vi_vj} yields (iii).

\subsection{Proof of Corollary 1}

For the original model, take $x_i=c_i^{\mathrm{orig}}$, $S=\mathcal R$, and $\rho=\rho_{\mathrm{orig}}$ in Theorem 1. From \eqref{eq:centered_models},
\begin{equation}
\bar c_{\mathcal R}^{\mathrm{orig}}
=\frac1R\sum_{i\in\mathcal R}c_i^{\mathrm{orig}}
=\bar\mu_{\mathcal R}^{\mathrm{orig}}-\mu_G^{\mathrm{orig}}.
\end{equation}
Hence
\begin{align}
v_i^{\mathrm{orig}}
&=\mu_i^{\mathrm{orig}}-\bar\mu_{\mathcal R}^{\mathrm{orig}} \notag\\
&=(\mu_i^{\mathrm{orig}}-\mu_G^{\mathrm{orig}})
-(\bar\mu_{\mathcal R}^{\mathrm{orig}}-\mu_G^{\mathrm{orig}})\notag\\
&=c_i^{\mathrm{orig}}-\bar c_{\mathcal R}^{\mathrm{orig}}.
\end{align}
Thus $v_i^{\mathrm{orig}}$ is exactly $v_i$ defined in \eqref{eq:subset}. Properties (i)--(iii) of Theorem 1 then hold. In particular,
\begin{equation}
\begin{aligned}
\|v_i^{\mathrm{orig}}\|^2
&=\rho_{\mathrm{orig}}^2\frac{C(R-1)}{R(C-1)},\notag\\
v_i^{\mathrm{orig}}\cdot v_j^{\mathrm{orig}}
&=-\frac{\rho_{\mathrm{orig}}^2C}{R(C-1)},\notag\\
\cos(v_i^{\mathrm{orig}},v_j^{\mathrm{orig}})
&=-\frac1{R-1}.
\end{aligned}
\label{eq:orig_R}
\end{equation}
For the retrained model, the number of classes is $R$. Taking $x_i=c_i^{\mathrm{ret}}$, $C=R$, $S=\mathcal R$, and $\rho=\rho_{\mathrm{ret}}$ in Theorem 1 gives $n=R$. By \eqref{eq:centered_models},
\begin{equation}
\bar c_{\mathcal R}^{\mathrm{ret}}
=\frac1R\sum_{i\in\mathcal R}c_i^{\mathrm{ret}}
=\bar\mu_{\mathcal R}^{\mathrm{ret}}-\mu_{\mathcal R}^{\mathrm{ret}}=0.
\end{equation}
Thus $v_i^{\mathrm{ret}}=c_i^{\mathrm{ret}}$, and
\begin{equation}
\begin{aligned}
\|v_i^{\mathrm{ret}}\|^2
&=\rho_{\mathrm{ret}}^2\frac{R(R-1)}{R(R-1)}
=\rho_{\mathrm{ret}}^2\notag,\\
\cos(v_i^{\mathrm{ret}},v_j^{\mathrm{ret}})
&=-\frac1{R-1}.
\end{aligned}
\label{eq:ret_R}
\end{equation}
Combining \eqref{eq:orig_R} and \eqref{eq:ret_R} proves \eqref{eq:cor1}.

\subsection{Proof of Corollary 2}

For $\mathcal C$-centering, we subtract the global mean $\mu_G^{\mathrm{orig}}$. By \eqref{eq:centered_models}, the result is $c_i^{\mathrm{orig}}$, so $\kappa_{\mathcal C}$ measures the cosine between the $c_i^{\mathrm{orig}}$. For $i\ne j\in\mathcal R$, \eqref{eq:etf} and $\|c_i^{\mathrm{orig}}\|=\|c_j^{\mathrm{orig}}\|=\rho_{\mathrm{orig}}$ yield
\begin{equation}
\kappa_{\mathcal C}
=\frac{c_i^{\mathrm{orig}}\cdot c_j^{\mathrm{orig}}}
{\|c_i^{\mathrm{orig}}\|\|c_j^{\mathrm{orig}}\|}
=\frac{-\rho_{\mathrm{orig}}^2/(C-1)}{\rho_{\mathrm{orig}}^2}
=-\frac1{C-1}.
\label{eq:kappaC}
\end{equation}
For $\mathcal R$-centering, we subtract $\bar\mu_{\mathcal R}^{\mathrm{orig}}$. By \eqref{eq:v_R}, the result is $v_i^{\mathrm{orig}}$, and $v_i^{\mathrm{orig}}=c_i^{\mathrm{orig}}-\bar c_{\mathcal R}^{\mathrm{orig}}$. Taking $x_i=c_i^{\mathrm{orig}}$ and $S=\mathcal R$ in Theorem 1 gives
\begin{equation}
\kappa_{\mathcal R}=-\frac1{R-1}.
\label{eq:kappaR}
\end{equation}
Both quantities are independent of $i,j$. Therefore
\begin{align}
\kappa_{\mathcal R}-\kappa_{\mathcal C}
&=-\frac1{R-1}+\frac1{C-1}\notag\\
&=\frac{-(C-1)+(R-1)}{(R-1)(C-1)} \notag\\
&=-\frac{C-R}{(R-1)(C-1)}\notag\\
&=-\frac{k}{(R-1)(C-1)}.
\label{eq:kappa_diff}
\end{align}
Since $k\ge0$, when $k>0$ we have $\kappa_{\mathcal R}<\kappa_{\mathcal C}<0$, so $\mathcal R$-centering makes the retained-class cosines more negative. Moreover,
\begin{equation}
\frac{\kappa_{\mathcal R}}{\kappa_{\mathcal C}}
=\frac{C-1}{R-1}
=1+\frac{k}{R-1}.
\label{eq:kappa_ratio}
\end{equation}
The relative change depends only on $C$ and $R$, and not on $\rho_{\mathrm{orig}}$. When $k=0$, the two quantities coincide.

\subsection{Proof of Corollary 3}

By Corollary 1,
\begin{equation}
\kappa_{\mathcal R}^{\mathrm{ret}}-\kappa_{\mathcal R}=0.
\end{equation}
By Corollary 2,
\begin{equation}
\kappa_{\mathcal R}-\kappa_{\mathcal C}
=-\frac{k}{(R-1)(C-1)}.
\end{equation}
Therefore
\begin{align}
\kappa_{\mathcal R}^{\mathrm{ret}}-\kappa_{\mathcal C}
&=(\kappa_{\mathcal R}^{\mathrm{ret}}-\kappa_{\mathcal R})
+(\kappa_{\mathcal R}-\kappa_{\mathcal C})\notag\\
&=-\frac{k}{(R-1)(C-1)}.
\end{align}

\subsection{Proof of Theorem 2}

Using \eqref{eq:centered} and \eqref{eq:means},
\begin{equation}
\sum_{i\in\mathcal C}c_i
=\sum_{i\in\mathcal C}\mu_i-C\bar\mu_{\mathcal C}=0.
\end{equation}
This proves (i). Taking the squared norm gives
\begin{equation}
\Bigl\|\sum_{i\in\mathcal C}c_i\Bigr\|^2
=\sum_{i\in\mathcal C}\|c_i\|^2+\sum_{i\ne j}c_i\cdot c_j=0,
\label{eq:zero_expand}
\end{equation}
so $\sum_{i\ne j}c_i\cdot c_j=-S_2$, which proves (ii). Multiplying the $i$-th row of $G$ by the all-ones vector gives $c_i\cdot\sum_{j\in\mathcal C}c_j=0$, so $G\mathbf 1=0$. Since $\mathbf 1\ne0$, zero is an eigenvalue of $G$.

\subsection{Proof of Theorem 3}

By Theorem 2(ii), the numerator is $-S_2$. The denominator satisfies
\begin{equation}
\sum_{i\ne j}\|c_i\|\|c_j\|
=\Bigl(\sum_i\|c_i\|\Bigr)^2-\sum_i\|c_i\|^2
=S_1^2-S_2.
\end{equation}
Dividing the two quantities proves \eqref{eq:ratio}.

\subsection{Proof of Theorem 4}

Twice the sum over unordered pairs is the sum over ordered pairs, so
\begin{align}
2\sum_{i<j}\|\Delta_{ij}\|^2
&=\sum_{i\ne j}\bigl(\|c_i\|^2+\|c_j\|^2-2c_i\cdot c_j\bigr) \notag\\
&=2(C-1)S_2-2(-S_2)\notag\\
&=2CS_2.
\end{align}
This proves (i). By the cosine rule,
\begin{equation}
\|\Delta_{ij}\|^2
=\|c_i\|^2+\|c_j\|^2-2\|c_i\|\|c_j\|\cos(c_i,c_j),
\end{equation}
which rearranges to (ii).

\subsection{Proof of Theorem 5}

By $c_i=v_i-\eta$,
\begin{align}
c_i\cdot c_j
&=v_i\cdot v_j-\eta\cdot v_i-\eta\cdot v_j+\|\eta\|^2 \notag\\
&=-\frac{\rho^2}{K-1}-a_i-a_j+\rho^2t.
\end{align}
This proves (i). Since
\begin{equation}
\sum_{i\ne j\in\mathcal K}(a_i+a_j)
=2(K-1)\sum_{i\in\mathcal K}a_i=0,
\end{equation}
summing (i) over all ordered pairs proves (ii).

For (iii), note that
\begin{align}
&\sum_{i\ne j\in\mathcal K}
\left[c_i\cdot c_j-\frac1{K(K-1)}\sum_{p\ne q\in\mathcal K}c_p\cdot c_q\right]^2 \notag\\
&\quad=\sum_{i\ne j\in\mathcal K}(a_i+a_j)^2 \notag\\
&\quad=\sum_{i\ne j\in\mathcal K}(a_i^2+a_j^2+2a_i a_j) \notag\\
&\quad=\sum_{i\ne j\in\mathcal K}(a_i^2+a_j^2)
+\sum_{i\ne j\in\mathcal K}2a_i a_j \notag\\
&\quad=2(K-1)\sum_{i\in\mathcal K}a_i^2
+2\left[\Bigl(\sum_{i\in\mathcal K}a_i\Bigr)^2-\sum_{i\in\mathcal K}a_i^2\right] \notag\\
&\quad=2(K-2)\sum_{i\in\mathcal K}a_i^2.
\end{align}
Dividing by $K(K-1)$ proves (iii).

\subsection{Proof of Theorem 6}

By Theorem 5(ii), the denominator in \eqref{eq:cross_ratio} is
\begin{equation}
\frac1{K(K-1)}\sum_{i\ne j\in\mathcal K}c_i\cdot c_j
=\rho^2\Bigl(t-\frac1{K-1}\Bigr).
\label{eq:denom_cross}
\end{equation}
For the numerator,
\begin{equation}
\frac1{KU}\sum_{i\in\mathcal K}\sum_{u\in\mathcal U}(c_i\cdot c_u)
=\frac1{KU}\Bigl(\sum_{u\in\mathcal U}c_u\Bigr)
\cdot\Bigl(\sum_{i\in\mathcal K}c_i\Bigr).
\label{eq:num_cross}
\end{equation}
Using $\sum_{i\in\mathcal K}\mu_i=K\bar\mu_{\mathcal K}$ and $\mu_G=\bar\mu_{\mathcal K}+\eta$, we obtain
\begin{align}
\sum_{i\in\mathcal K}c_i
&=K\bar\mu_{\mathcal K}-K(\bar\mu_{\mathcal K}+\eta)
=-K\eta.
\end{align}
Using $\eta=(U/C)(\bar\mu_{\mathcal U}-\bar\mu_{\mathcal K})$, we obtain
\begin{align}
\sum_{u\in\mathcal U}c_u
&=\sum_{u\in\mathcal U}\mu_u-U\bar\mu_{\mathcal C} \notag\\
&=U\bar\mu_{\mathcal U}-U\bar\mu_{\mathcal K}-U\eta \notag\\
&=C\eta-U\eta \\
&=K\eta.
\end{align}
Combining the two equations yields
\begin{equation}
\sum_{i\in\mathcal K}\sum_{u\in\mathcal U}(c_i\cdot c_u)
=(K\eta)\cdot(-K\eta)=-K^2\|\eta\|^2.
\label{eq:cross_proof}
\end{equation}
This proves \eqref{eq:cross_sum}. Since $\|\eta\|^2=t\rho^2$,
\begin{equation}
\frac1{KU}\sum_{i\in\mathcal K}\sum_{u\in\mathcal U}(c_i\cdot c_u)
=-\frac KU t\rho^2.
\label{eq:num_avg}
\end{equation}
Combining \eqref{eq:denom_cross} and \eqref{eq:num_avg} proves \eqref{eq:cross_ratio}.

\section{Experimental Setup}
\subsection{Datasets Introduction}

To verify the proposed method, we conduct a systematic experimental evaluation on three public image classification benchmarks, namely CIFAR-10, CIFAR-100, and Tiny-ImageNet, using a ResNet18 backbone.

CIFAR-10 and CIFAR-100 are standard benchmarks in image classification. The CIFAR family contains 60,000 RGB images of size $32\times32$ pixels and covers diverse object categories such as airplanes, cars, and cats. CIFAR-10 contains 10 classes with 6,000 images per class. Its training and test sets contain 50,000 and 10,000 images, respectively. CIFAR-100 extends the benchmark to 100 classes with 600 images per class and uses the same training/test split of 50,000/10,000.

Tiny-ImageNet is a simplified large-scale version of ImageNet. It contains 200 target classes, with 500 training images, 50 validation images, and 50 test images per class. All images are RGB images of size $64\times64$ pixels.

\subsection{Training Configuration}
All original models are trained from scratch with the cross-entropy loss
over the full class set. We use SGD with momentum $0.9$, Nesterov
acceleration, weight decay $5\times10^{-4}$, and batch size $128$. The
base learning rate is $0.1$, with a five-epoch linear warm-up followed by
cosine decay to $10^{-5}$, and each model is trained for $150$ epochs.
Retraining adopts the same loss, optimizer, learning-rate schedule, batch
size, and weight decay. All experiments run on a single NVIDIA Tesla
V100S-PCIE-32GB GPU with PyTorch~2.5.1 and CUDA~12.1.

\section{Baseline Methods}

We compare the proposed method with eight representative baseline methods,
namely FT, NegGrad+, Random-label, SCRUB, UNSIR, SSD, BiasShift, and POUR-D.

FT is a fine-tuning baseline. It updates the model using only the retain set
and does not use a forget-specific unlearning objective.

NegGrad+ \cite{ref27} is a gradient-based unlearning strategy. It performs
gradient ascent on the forget set to increase the model loss on forget samples
while imposing a loss constraint on the retain set, thereby weakening the
model's memory of the target classes and limiting side effects on the retained
classes.

Random-label \cite{ref24} uses label corruption for unlearning. It assigns
random incorrect labels to forget samples and fine-tunes the model with these
noisy labels as supervision. This forces the model to fit a random mapping and
systematically destroys its ability to preserve the original decision boundary
of the forget classes.

SCRUB \cite{ref28} is a teacher--student unlearning method. It trains the
unlearned model to match the original model on the retain set while moving away
from it on the forget set.

UNSIR \cite{ref30} uses a two-stage noise-injection-and-repair framework. It
first optimizes adversarial noise for the forget classes and adds the noise to
the model weights to maximize the prediction error on forget samples. It then
uses retained data to repair the damaged model, thereby restoring the
discriminative ability of the retained task while ensuring forgetting.

SSD \cite{ref45} is an unlearning method that does not require iterative
updates. Its core idea is to estimate the Fisher information of model parameters
on the full training set and the forget set, compare the two information values,
select synapses that are relatively important for the forget set but less
important for the overall task, and selectively damp them. This achieves class
unlearning in a single step.

BiasShift \cite{ref38} is an extremely simple and effective output-level
unlearning method. It subtracts a large value from the classification-head bias
of each forget class to reduce the model's prior preference for that class. This
causes the model to exclude the forget class for any input.

POUR-D \cite{ref12} uses projection distillation for unlearning. It treats the
features obtained by orthogonal projection of the simplex ETF as a teacher,
distills the student feature extractor on the forget set, and aligns the
student output with the projected geometry, thereby removing the forget-class
directions at the representation level.

\end{document}